\documentclass[letterpaper]{article} %
\usepackage{aaai2027} %
\usepackage[hyphens]{url} %
\usepackage{graphicx} %
\usepackage{natbib} %
\usepackage{caption} %
\usepackage{algorithm}
\usepackage{algorithmic}
\usepackage{amsmath}
\usepackage{amssymb}
\usepackage{bm}

\usepackage{newfloat}
\usepackage{listings}
\DeclareCaptionStyle{ruled}{labelfont=normalfont,labelsep=colon,strut=off} %
\floatstyle{ruled}
\newfloat{listing}{tb}{lst}{}
\floatname{listing}{Listing}
\newif\ifappendices \appendicestrue
\newcommand{\appx}[1]{Appendix~#1\ifappendices\else\ of the extended version\fi}

\newcommand{\bxi}{\boldsymbol{\xi}}
\newcommand{\bx}{\bm{x}}

\newcommand{\e}{{\mathrm{e}}}
\newcommand{\dd}{{\mathrm{d}}}
\newcommand{\Bnet}{\beta}

\newcommand{\fret}{f_{\mathrm{ret}}}
\newcommand{\gmax}{g_{\max}}
\newcommand{\ac}{\alpha_c}
\newcommand{\acEd}{\alpha_c^{\mathrm{ed}}}
\newcommand{\p}{\partial}

\title{\bfseries Thermodynamic Approach and Saddle-Dominated Capacity
\\of the LSE Dense Associative Memory}

\author{
    Tatiana Petrova,
    Evgeny Polyachenko,
    Radu State
}
\affiliations{
    Interdisciplinary Centre for Security, Reliability and Trust (SnT), University of Luxembourg\\
    tatiana.petrova@uni.lu, epolyach@gmail.com, radu.state@uni.lu
}

\begin{document}

\maketitle

\begin{abstract}
We study the retrieval capacity of the log-sum-exp (LSE) Dense Associative Memory, whose update is a softmax-attention step, on the $N$-sphere under the noise inevitable in real systems, set by a finite temperature $T$ of the environment. Above a critical load $\alpha^*$, retrieval is lost to Kramers escape into a collective non-retrieval basin. At leading order in $N$ this basin is set by the saddle of the softmax sum over non-retrieval patterns; the resulting spinodal is the retrieval boundary, recovering the known $T = 0$ capacity. We call this boundary the \textit{saddle-dominated capacity}; at smaller loads the highest retrieval temperature is set by the best-aligned patterns. We validate the prediction with three Monte Carlo schemes: Full, Cone, and Bulk. Full samples all $M$ patterns directly. Cone restricts the pattern set to a cone around the target, matching Full at the shared budget and reaching much larger $M$. Bulk drops the patterns entirely and runs the chain on the analytical bulk potential, reaching $N$ large enough to approach the spinodal. 
\end{abstract}

\begin{links}
    \link{Code}{https://doi.org/10.5281/zenodo.25085304}
    \ifappendices\else\link{Extended version}{https://arxiv.org/abs/XXXX.XXXXX}\fi
\end{links}

\section{Introduction}

Modern dense associative memory (DAM) models originate with \citet{krotov2016dense}, who generalized the classical Hopfield network~\citep{Hopfield1982} from pairwise to higher-order interactions. This raised the storage capacity, i.e. the number of patterns that can be reliably retrieved from a sufficiently close starting point, from linear to polynomial in $N$. Pushing the polynomial degree to infinity changes the character of the capacity from polynomial to exponential. For binary neurons, $\{-1,+1\}^{N}$, the limiting capacity is $M_{\rm c} = \exp(\alpha_{\rm c} N)$ with load $\alpha_{\rm c} = (\ln 2)/2 \approx 0.35$~\citep{demircigil2017model}.

The same exponential scaling carries over to continuous states. \citet{ramsauer2021hopfield} introduced a modern Hopfield network whose state is a continuous vector $\bx \in \mathbb{R}^N$, with a log-sum-exp (LSE) energy
\begin{equation}
H(\bx) = -\Bnet^{-1}\ln\sum_{\mu=1}^{M}\exp\!\big[-\Bnet\,N (1-\varphi^\mu(\bx)) \big]\,,
\label{eq:lse}
\end{equation}
where $\Bnet$ sets the sharpness with which the energy distinguishes patterns, and $\varphi^\mu(\bx)$ is the alignment of the vector $\bx$ with the $\mu$-th pattern $\bxi^\mu$,
\begin{equation}
    \varphi^\mu(\bm{x}) = N^{-1} \bm{x} \cdot \bm{\xi}^\mu\,.
    \label{eq:alignment}
\end{equation}
We take both the patterns and the state on the sphere $|\bxi^\mu|^2 = |\bx|^2 = N$, and the number of patterns exponential in the system size, $M = \exp(\alpha N)$, with the load $\alpha$ fixing the storage density.

The logarithm is what distinguishes the LSE energy from the polynomial and exponential models. It keeps the energy extensive in $N$ rather than exponentially large, and, acting as a smooth maximum, has a softmax gradient, so retrieval replaces the state by a softmax-weighted average of the stored patterns, exactly the attention mechanism of transformers. Model~\eqref{eq:lse} is the Gaussian-kernel member of a broader family of kernel-based energies. For example, replacing the Gaussian by the compactly supported Epanechnikov kernel gives the log-sum-ReLU (LSR) model~\citep{hoover2025dense}.

The capacity of the LSE model has been estimated in several works. \citeauthor{ramsauer2021hopfield} gave a crude lower bound on the capacity $\alpha_c(\Bnet)$, defined by Eq.~\eqref{eq:ramsauer_capacity} below. More recently, \citet{lucibello2024exponential} determined the true zero-temperature threshold, reproduced by Eq.~\eqref{eq:capacity_T0} below. At $\Bnet=1$ the two read $\alpha_c \approx 0.316$ and $\alpha_c \approx 0.623$, respectively, and both depend on $\Bnet$.

A natural question is how retrieval survives persistent disturbances, such as device variability and drift in neuromorphic hardware or radiation in orbit. We describe them as thermal noise at the temperature $T$ of a bath, a parameter independent of $\Bnet$. In polynomial DAMs, finite $T$ results in a failure mode absent in deterministic retrieval~\citep{rooke2026stochastic}. The retrieval behavior is displayed most directly in the load-temperature plane $(\alpha, T)$, in which boundary lines separate the retrieval, non-retrieval, and metastable domains (where the retrieval state has a finite, possibly very long, lifetime). We define the capacity at temperature $T$ as the largest load at which the retrieval minimum exists as $N \to \infty$. This spinodal separates the metastable and non-retrieval domains. \citet{icml2026theory} derived a boundary $\alpha_c(\Bnet, T)$ for both the LSE and LSR kernels as the point where the retrieval and non-retrieval free energies are equal, with a Gaussian inter-pattern alignment density (see Section~\ref{sec:theory}). For LSE, with the non-retrieval energy set by the single best-aligned competing pattern, this yields a zero-temperature limit $\alpha_c = 1/2$ for $\Bnet\ge 1$, in conflict with the exact threshold above. Direct Monte Carlo simulations~\citep{iclr2026mc} appeared to confirm it, but only at $\Bnet=1$ and limited $N$. Since the discrepancy opens only at large $N$, such a check could not reveal it.

We revisit the LSE capacity on the $N$-sphere, both analytically and by three Monte Carlo schemes, across the $(\alpha, T)$ plane. The exact spherical alignment density vanishes at perfect alignment, so no single competing pattern reaches the target and the retrieval state keeps a finite basin at any load. We derive here, for the first time, the finite-$T$ retrieval boundary of the LSE DAM from this density, and treat retrieval as a metastable state lost by thermally activated (Kramers) escape over a barrier. The main results hold at leading order in $N$ for patterns drawn independently and uniformly on the sphere. A critical load $\alpha^*$, at which the best-aligned pattern reaches the saddle alignment of the non-retrieval sum, separates two regimes.
\begin{enumerate}
\item \textit{Capacity.} Above $\alpha^*$ the retrieval boundary is the spinodal $\ac(\Bnet, T)$, Eq.~\eqref{eq:capacity_T_sp}, and below $\alpha^*$ the load at which the best-aligned pattern reaches the retrieval alignment.
\item \textit{Mechanism.} Above $\alpha^*$ retrieval is lost by escape into the collective non-retrieval basin, below $\alpha^*$ by escape toward one of the best-aligned patterns.
\item \textit{Finite $N$.} In a run of $T_{\rm MC}$ steps, Kramers escape places the observed boundary below the spinodal, Eq.~\eqref{eq:bulk_kramers}, and the gap closes as $N$ grows. Monte Carlo tests this at $\Bnet = 1$ (Sections~\ref{sec:mc} and~\ref{sec:results}).
\end{enumerate}

The paper is organized as follows. Section~\ref{sec:theory} builds the finite-temperature retrieval theory and derives the spinodal $\alpha_c(\Bnet, T)$. Section~\ref{sec:mc} describes the Full, Cone, and Bulk Monte Carlo schemes. Section~\ref{sec:results} validates the theory by presenting the stability $(\alpha, T)$-diagram and examines the finite-$N$ behavior. Section \ref{sec:discussion} collects the results and discusses further extension of this work.

\section{Retrieval at large $N$ and finite $T$}
\label{sec:theory}

Let the typical retrieval pattern be $\bxi^1$ and a non-retrieval pattern $\bxi$ be drawn independently and uniformly from the sphere of radius $\sqrt N$ in $\mathbb{R}^N$. The alignment $\varphi(\bxi) = \varphi^1(\bxi)$ is the cosine of the angle between them.
By rotational symmetry, we may fix the first pattern along the coordinate axis $\bm e_1$ and treat the non-retrieval pattern as a unit vector $\bm u$ uniformly distributed on $S^{N-1}$. The alignment is its first coordinate, $\varphi=u_1$, and we seek the density of $u_1$ induced by the uniform measure on the sphere. The probability that $u_1$ lies in $[\varphi,\varphi+\dd\varphi]$ equals the area of the corresponding spherical band divided by the total area of $S^{N-1}$. Decomposing $\bm u=(u_1,\bm u_\perp)$, the constraint $|\bm u|=1$ fixes $|\bm u_\perp|=\sqrt{1-\varphi^2}$, so the points at height 
$\varphi$ form a sphere $S^{N-2}$ of radius $\sqrt{1-\varphi^2}$, with surface area $\propto (1-\varphi^2)^{(N-2)/2}$. The band thickness is $\dd\varphi/\sqrt{1-\varphi^2}$, since the surface is inclined with respect to the axis. Normalizing the band area
$\propto(1-\varphi^2)^{(N-3)/2}\dd\varphi$ gives the density
\begin{equation}
h(\varphi)=C_N(1-\varphi^2)^{(N-3)/2}
\label{eq:exact_density}
\end{equation}
with the normalization constant
\begin{equation}
C_N=\frac{\Gamma(N/2)}{\sqrt\pi\;\Gamma\!\big((N-1)/2\big)}\,.
\end{equation}

The density is symmetric about $\varphi=0$, with mean zero and variance $1/N$. As $N\to\infty$ it approaches a Gaussian,
\begin{equation}
    h(\varphi)\;\longrightarrow \;\sqrt{\tfrac{N}{2\pi}} \; \e^{-N\varphi^2/2}\,,
    \label{eq:gaussian} 
\end{equation}
so distinct high-dimensional patterns are nearly orthogonal: typical alignments are of order $N^{-1/2}$. 

In addition to patterns uniform on the $N$-sphere, with inter-pattern alignment density~\eqref{eq:exact_density}, \citet{lucibello2024exponential} also considered i.i.d.-Gaussian patterns, whose components are independent $\mathcal N(0,1)$ variables, for which the alignment density~\eqref{eq:gaussian} is \textit{exact} at large $N$ by the CLT. 

They identify two non-retrieval phases: \textit{condensed}, where a single competing pattern dominates the energy; and \textit{uncondensed}, where exponentially many patterns contribute. For i.i.d.-Gaussian patterns, which phase sets the capacity depends on $\Bnet$. For $\Bnet \geq 1$ it is the condensed phase: $\varphi_{\max} = \sqrt{2\alpha}$ reaches $1$ at $\alpha_c = 1/2$. For $\Bnet \leq 1$ it is the uncondensed phase, which gives $\alpha_c = \Bnet(1 - \Bnet/2)$.

Through the Gaussian approximation~\eqref{eq:gaussian} of the alignment density, Petrova et~al.\ recover this analysis via a noise-floor saddle: their kernel-limited and load-limited regimes coincide with the uncondensed and condensed phases, and the resulting $\alpha_c(\Bnet)$ matches the Gaussian-pattern threshold in both regimes. Under the exact density~\eqref{eq:exact_density}, however, the load-limited (condensed) regime gives
\begin{equation}
    \varphi_{\max} = \sqrt{1 - \e^{-2\alpha}}\,,
    \label{eq:varphi_max}
\end{equation}
below 1 at every finite $\alpha$: the vanishing of~\eqref{eq:exact_density} at $\varphi = 1$ leaves a tail too thin for $M = \e^{\alpha N}$ samples to populate the edge. The Gaussian retains a tail $\e^{-N/2}$ at $\varphi = 1$, and $M \e^{-N/2}$ reaches order unity at $\alpha = 1/2$: this is where the Gaussian threshold sits. Under the exact density the load-limited (condensed) regime plays no role at $T = 0$; the threshold is set entirely by the kernel-limited (uncondensed) regime, which we now evaluate with the exact density~\eqref{eq:exact_density} rather than its Gaussian approximation.

We split the softmax sum~\eqref{eq:lse} into a retrieval term and a sum over the $M-1$ non-retrieval patterns,
\begin{align}
S(\bx) \equiv \exp\!\big[\Bnet\,N (\varphi(\bx) - 1)\big] + S_{\rm nr}(\bx)\,,
\label{eq:softmax_sum}\\
S_{\rm nr}(\bx) \equiv \sum_{\mu=2}^{M} \exp\!\big[\Bnet\,N (\varphi^\mu(\bx) - 1)\big]\,.
\label{eq:comp_sum}
\end{align}
The non-retrieval patterns are i.i.d. uniform on the sphere and independent of $\bm x$, so by rotational symmetry $S_{\rm nr}(\bm x)$ has the same distribution at every $\bm x$ with $|\bm x|^2 = N$. We evaluate it at $\bm x = \bxi^1$, where the projections $\varphi^\mu(\bxi^1)$ are the inter-pattern alignments drawn from~\eqref{eq:exact_density}:
\begin{equation}
    S_{\rm nr} \approx M \int_{-1}^{1} \dd\varphi\, h(\varphi) \exp[\Bnet N(\varphi - 1)]\,.
    \label{eq:comp_integral}
\end{equation}
The large-$N$ limit of~\eqref{eq:comp_integral} is set by a saddle point. The
saddle $\varphi^*$ solves $\p g(\varphi, \Bnet)/\p\varphi = 0$, with
\begin{equation}
    g(\varphi, \Bnet) = \ln(1-\varphi^2)/2 + \Bnet\,\varphi\,.
\end{equation}
This gives the saddle point at
\begin{equation}
\varphi^*(\Bnet) = \frac{\sqrt{1+4\Bnet^2} - 1}{2\Bnet}\,,
\label{eq:saddle}
\end{equation}
and the saddle value
\begin{equation}
g_{\max}(\Bnet) = g(\varphi^*, \Bnet) = \frac12 \ln(1 - \varphi^{*\,2}) + \Bnet\,\varphi^*\,.
\label{eq:saddle_value}
\end{equation}
The leading-order (LO) non-retrieval sum is then
\begin{equation}
    S_{\rm nr} \sim \exp[N(\alpha + g_{\max}(\Bnet) - \Bnet)]\,.
    \label{eq:comp_saddle}
\end{equation}
Carried to $\mathcal{O}(1)$ in the prefactor (derivation in \appx{A}),
\begin{equation}
    S_{\rm nr} \approx \frac{\e^{N[\alpha + g_{\max}(\Bnet) - \Bnet]}}{\sqrt{1-\varphi^{*4}(\Bnet)}}\,,
    \label{eq:comp_laplace}
\end{equation}
with prefactor $\approx 1.082$ at $\Bnet = 1$, used in the finite-$N$ analysis of Section~\ref{sec:results}.

The internal energy density $u = H/N$ from~\eqref{eq:lse} reads
\begin{equation}
    u(\varphi) = \begin{cases}
        1 - \varphi & \text{retrieval dominates}, \\
        1 - (\alpha + g_{\max})/\Bnet & \text{non-retrieval dominates}.
    \end{cases}
    \label{eq:u_piecewise}
\end{equation}
The two branches meet in a cusp at
\begin{equation}
\varphi_c(\alpha, \Bnet) = (\alpha + g_{\max}(\Bnet))/\Bnet\,,
\label{eq:cusp}
\end{equation}
where dominance switches. At zero temperature the retrieval minimum sits at
$\varphi = 1$; it is the global minimum as long as $\varphi_c < 1$, giving the
zero-temperature capacity
\begin{equation}
\ac(\Bnet) = \Bnet - g_{\max}(\Bnet)\,.
\label{eq:capacity_T0}
\end{equation}
This boundary matches the exact spherical threshold of \citeauthor{lucibello2024exponential} at every $\Bnet$. The capacity grows from $\sim\Bnet$ at small $\Bnet$ to $\tfrac12 \ln\Bnet$ at
large $\Bnet$; at $\Bnet = 1$ it is $\approx 0.623$.

The integral~\eqref{eq:comp_integral} is in fact elementary: substituting $\varphi = \cos\theta$ maps the spherical density onto the kernel of the integral representation of the modified Bessel function $I_\nu(z)$~\citep[8.431.3]{gradshteyn2015}, and at $\nu = N/2 - 1$, $z = \Bnet N$ this gives for $N > 1$
\begin{equation}
S_{\rm nr} = M \Gamma\Big(\tfrac{N}{2}\Big)\left(\frac{2}{\Bnet N}\right)^{\!N/2-1}\!\!\e^{-\Bnet N}\,I_{N/2-1}(\Bnet N)\,.
\label{eq:comp_exact}
\end{equation}
Expression~\eqref{eq:comp_exact} gives the disorder expectation of the sum~\eqref{eq:comp_sum}. It describes a typical sample only for $\alpha > \alpha^*$, where $\alpha^*$ is defined by $\varphi_{\max}(\alpha^*) = \varphi^*$ (\appx{B}). Below $\alpha^*$ no pattern typically lies near $\varphi^*$, and the sum is set by the best-aligned patterns.

\begin{figure}[t]
\centering
\includegraphics[width=0.45\textwidth]{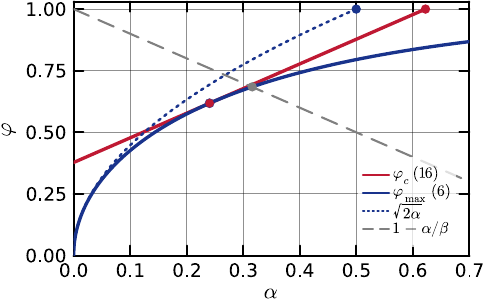}
\caption{Threshold curves at $\Bnet = 1$. Red straight line:
$\varphi_c(\alpha)$, Eq.\,\eqref{eq:cusp}, tangent to the blue solid curve at the saddle $\varphi=\varphi^*(\Bnet)$ (red rimmed dot at $\alpha^* \approx 0.241$, \appx{B}). Blue solid: the exact-density extreme alignment~\eqref{eq:varphi_max}.
Blue dotted: $\sqrt{2\alpha}$, from the Gaussian approximation. Grey dashed: $1 - \alpha/\Bnet$, the condition of \citet{ramsauer2021hopfield}.}
\label{fig:varphi}
\end{figure}

Above $\alpha^*$ a typical sample has no pattern with $\varphi > \varphi_{\max}$. Its sum is therefore~\eqref{eq:comp_sum} restricted to $\varphi < \varphi_{\max}$. This keeps the mean at leading order, since $\varphi^*$ lies inside the range. Each of the independent terms is then at most $\e^{\Bnet N(\varphi_{\max} - 1)}$, so the relative variance of the sum is at most this bound divided by the mean~\eqref{eq:comp_saddle}, which gives $\e^{-\Bnet N(\varphi_c - \varphi_{\max})}$. It vanishes as $N \to \infty$, since $\varphi_c > \varphi_{\max}$ except at $\alpha^*$ (Fig.~\ref{fig:varphi}). The sum thus concentrates on its mean at every load above $\alpha^*$.

\citeauthor{ramsauer2021hopfield} bound each term in \eqref{eq:comp_sum} by its largest, $\exp[\Bnet N(\varphi^\mu - 1)] \leq \exp[\Bnet N(\varphi_{\max} - 1)]$, giving
\begin{equation}
    S_{\rm nr} \leq M\e^{-\Bnet N(1-\varphi_{\max})} = \e^{N(\alpha - \Bnet(1-\varphi_{\max}))}\,,
    \label{eq:ramsauer_bound}
\end{equation}
which exceeds the retrieval term once $\varphi_{\max} > 1 - \alpha/\Bnet$. Inserting $\varphi_{\max}$ from~\eqref{eq:varphi_max} gives their capacity equation
\begin{equation}
    (1 - \e^{-2\alpha})^{1/2} = 1 - \frac{\alpha}{\Bnet}\,.
    \label{eq:ramsauer_capacity}
\end{equation}
\appx{C} derives Eqs.~\eqref{eq:ramsauer_bound} and~\eqref{eq:ramsauer_capacity} from their Theorem~5 in our notation.

Fig.~\ref{fig:varphi} compares the three capacity estimates at $\Bnet = 1$. The straight red cusp line $\varphi_c$~\eqref{eq:cusp} reaches $\varphi = 1$ at the saddle-point capacity~\eqref{eq:capacity_T0} (red dot). The solid blue curve is the exact-density extreme alignment~\eqref{eq:varphi_max} and it never reaches $\varphi = 1$. Its Gaussian approximation $\sqrt{2\alpha}$ (dotted blue), by contrast, does reach $\varphi = 1$ at $\alpha = 1/2$ (blue dot), the condensed-phase capacity for $\Bnet \geq 1$. 
The condition $1 - \alpha/\Bnet$ (grey dashed)~\eqref{eq:ramsauer_capacity} crosses the blue curve at the \citeauthor{ramsauer2021hopfield} capacity, which lies below the saddle-point capacity at every $\Bnet$.

The red line is tangent to the blue solid curve at every $\Bnet$: as $\Bnet$ varies, the tangency point sweeps the entire blue solid curve. This follows from the Legendre conjugacy between $g_{\max}(\Bnet)$ and $\varphi_{\max}(\alpha)$, derived in \appx{B}. The consequence is that the cusp $\varphi_c(\alpha, \Bnet)$ lies above the maximum alignment $\varphi_{\max}(\alpha)$ at every $\alpha$, touching it only at $\alpha^*$. No competing pattern therefore lies inside the retrieval cap $\varphi > \varphi_c$.

A state inside the cap can still lie as close to the best-aligned competitor as to the target. Their midpoint has the same alignment with both,
\begin{equation}
\varphi_{\rm mid}(\alpha) = \bigl[(1 + \varphi_{\max}(\alpha))/2\bigr]^{1/2}\,.
\label{eq:varphi_mid}
\end{equation}
The load $\alpha_{\rm mid}$ defined by $\varphi_{\rm mid}(\alpha_{\rm mid}) = \varphi_c(\alpha_{\rm mid}, \Bnet)$ is~$\approx 0.579$ at $\Bnet = 1$. Below $\alpha_{\rm mid}$ the midpoint lies inside the cap, so escape can pass through a single competitor. Above $\alpha_{\rm mid}$ the midpoint lies outside the cap, and this route is closed. At large $N$, however, retrieval is lost through a competitor only below $\alpha^*$. Above $\alpha^*$ it is lost to the collective basin on both sides of $\alpha_{\rm mid}$.

\begin{figure}[t]
\centering
\includegraphics[width=0.45\textwidth]{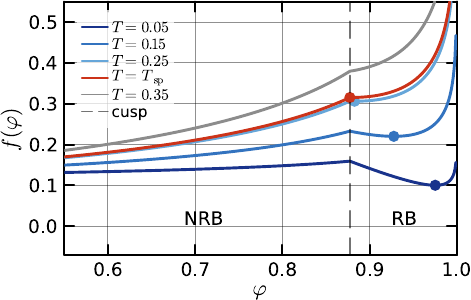}
\caption{Leading-order free energy density $f(\varphi)$ at $\alpha=0.5$, $\Bnet=1$, for several $T$. RB: retrieval basin; NRB: non-retrieval basin (where the non-retrieval term dominates); cusp at $\varphi\approx 0.877$ (dashed grey). Coloured dots mark the RB minima; they disappear at the spinodal temperature
$T_{\rm sp}(\alpha, \Bnet) \approx 0.262$.}
\label{fig:cusp}
\end{figure}

At $T > 0$ the entropy density~(Petrova et~al.\ \citeyear{icml2026theory})
\begin{equation}
    s(\varphi) = \tfrac{1}{2} \ln(1 - \varphi^2)\,,
    \label{eq:entropy}
\end{equation}
adds to the internal energy, giving the target-basin free energy density 
\begin{multline}
    f(\varphi) = u(\varphi) - T\,s(\varphi) \\= 1 -\max(\varphi, \varphi_c) - \tfrac{T}{2}\ln(1-\varphi^2)\,,
    \label{eq:free_en}
\end{multline}
plotted in Fig.~\ref{fig:cusp} for $\alpha = 0.5$, $\Bnet = 1$ and several $T$. The profile has two minima: one at $\varphi \approx 0$ from the non-retrieval sum, one at $\varphi \approx 1$ from the retrieval term. The retrieval minimum shifts from $\varphi = 1$ at $T = 0$ to
\begin{equation}
    \varphi_{\rm eq}(T) \equiv \tfrac{1}{2}(\sqrt{T^2 + 4} - T)
    \label{eq:phi_eq}
\end{equation}
at $T > 0$~(Petrova et~al.\ \citeyear{icml2026theory}), and disappears at the spinodal
$\varphi_{\rm eq}(T) = \varphi_c(\alpha, \Bnet)$, giving
\begin{equation}
    T_{\mathrm{sp}}(\alpha, \Bnet) \;=\; \frac{\Bnet^2 - (\alpha + \gmax(\Bnet))^2}
              {\Bnet\,(\alpha + \gmax(\Bnet))}\,.
    \label{eq:spinodal}
\end{equation}
Inverting~\eqref{eq:spinodal} at fixed $T$ gives the spinodal capacity
\begin{equation}
    \ac(\Bnet, T) = \Bnet \varphi_{\rm eq}(T) - g_{\max}(\Bnet)\,,
    \label{eq:capacity_T_sp}
\end{equation}
the central result of this section: the finite-temperature extension of the exact zero-temperature threshold. This capacity holds for $\alpha \ge \alpha^*$. For $\alpha < \alpha^*$ the boundary is set by the best-aligned patterns and follows from $\varphi_{\max}(\alpha) = \varphi_{\rm eq}(T)$.

At $T = 0$ the retrieval minimum is global and the non-retrieval minimum is local. The equal-depth curve
\begin{equation}
    \acEd(\Bnet, T) \;=\; \Bnet\,[\,1 - \fret(T)\,] - g_{\max}(\Bnet)
    \label{eq:capacity_T}
\end{equation}
with retrieval free energy
\begin{equation}
    \fret(T) = (1 - \varphi_{\rm eq}) - \tfrac{T}{2}\ln(1 - \varphi_{\rm eq}^2)
\end{equation}
marks the load at which the two minima become equally deep. Both~\eqref{eq:capacity_T_sp} and~\eqref{eq:capacity_T} reduce to~\eqref{eq:capacity_T0} at $T = 0$.

The retrieval minimum exists for $T < T_{\mathrm{sp}}(\alpha, \Bnet)$. Its barrier $\Delta f$ shrinks smoothly with $T$, and the Kramers escape rate $\sim \e^{-N \Delta f / T}$ grows smoothly with it. Across the equal-depth curve~\eqref{eq:capacity_T} the global and local minima switch roles, but the barrier, the rate, and the basin shapes all vary smoothly. The spinodal $\ac(\Bnet, T)$ is where the retrieval minimum itself disappears.

Monte Carlo sees this boundary through the escape time $\tau_{\rm esc}(T, N)$: a chain initialized in the retrieval basin leaves it once $\tau_{\rm esc}$ falls below the run budget $T_{\rm MC}$, which can happen already below the spinodal, since the basin is still present but no longer traps the chain for the full run. The observed boundary therefore lies below $\ac$ at finite $(N, T_{\rm MC})$; the $N$- and $T_{\rm MC}$-scaling of the gap is worked out in Section~\ref{sec:results}. At $T = 0$ the escape rate vanishes and retrieval persists whenever the retrieval minimum exists.

\section{Monte Carlo schemes}
\label{sec:mc}

The bottleneck for MC validation in DAMs with exponential capacity is the cost of evaluating the energy~\eqref{eq:lse} at each step, a sum over $M = \e^{\alpha N}$ patterns. We therefore introduce two approximations alongside the standard Metropolis scheme that evaluates the full sum~\citep[e.g.,][]{iclr2026mc}, and compare all three against the theory of Sec.~\ref{sec:theory}. Throughout this section we take $\Bnet = 1$.

\paragraph{Full.} This is the standard scheme of~\citet{iclr2026mc}, included so that comparisons are direct. All $M$ patterns are generated explicitly per disorder realization, and the log-sum is evaluated over all of them at every step. Cost per step is $\mathcal{O}(MN)$, dominated by the $M \times N$ matrix-vector product that yields the $M$ pattern-state alignments; we run on GPU and batch chains into a single matrix-matrix product to saturate the device. GPU memory fixes a pattern budget $M_0$. We take $N = \lfloor \ln M_0/\alpha \rceil$ and $M = \lfloor \e^{\alpha N} \rceil$, where $\lfloor\cdot\rceil$ is the nearest integer, so the load is exactly $\alpha$. At each $(\alpha, T)$ we draw 32 disorder realizations and follow two Metropolis replicas per realization, both initialised at the target $\bxi^1$. Each step proposes $\bx' = \sqrt N (\bx + \sigma\bm\eta)/|\bx + \sigma\bm\eta|$ with $\bm\eta \sim \mathcal N(0, I_N)$ and $\sigma = 2.4\,T/\sqrt N$. This proposal is symmetric on the sphere and is accepted with probability $\min\{1, \e^{-[H(\bx') - H(\bx)]/T}\}$. Each replica is equilibrated for $N_{\rm eq} = 2^{15}$ steps and sampled for $N_{\rm samp} = 2^{13}$ steps. Per cell we record the time-averaged target alignment.

\paragraph{Cone.}
This approximation rests on our finding that above $\alpha^*$ the non-retrieval basin is dominated by patterns whose alignment with the target is near the saddle $\varphi^*$. We introduce an alignment cutoff $\varphi_{\rm keep}$ that partitions the pattern set. Patterns with $\varphi^\mu(\bxi^1) \geq \varphi_{\rm keep}$ lie inside a spherical cone of half-angle $\arccos \varphi_{\rm keep}$ around $\bxi^1$; these are generated explicitly and enter the log-sum term-by-term. Patterns with $\varphi^\mu(\bxi^1) < \varphi_{\rm keep}$ form the passive bulk, absorbed into the constant
\begin{equation}
    \ln C_{\rm bulk} = \alpha N + \ln\int_{-1}^{\varphi_{\rm keep}} h(\varphi)\,\e^{\Bnet N \varphi}\,\dd\varphi\,,
    \label{eq:cbulk}
\end{equation}
which enters the log-sum alongside the in-cone exponentials. The number of in-cone patterns per disorder is a Poisson draw with mean $M\,p_{>}$, where $p_{>} = \Pr(\varphi \geq \varphi_{\rm keep})$ under the spherical density~\eqref{eq:exact_density}; we denote the actual in-cone count $K$. In the rescaled variable $y = (1 + \varphi)/2$ the spherical density is a symmetric Beta, and each in-cone alignment $\varphi^\mu(\bxi^1)$ is drawn from the truncated distribution
\begin{equation}
    y \sim \mathrm{Beta} \Bigl(\tfrac{N-1}{2}, \tfrac{N-1}{2}\Bigr)\,,
    \label{eq:beta-tail}
\end{equation}
with a uniform perpendicular direction on the $(N{-}2)$-sphere orthogonal to $\bxi^1$. The cone set is fixed once per disorder. For our $\varphi_{\rm keep}$, the in-cone pattern set is smaller than $M$ by orders of magnitude. Disorder count, replicas, initial condition, kernel, step size, equilibration and sampling lengths, and recorded observable are identical to Full. 

\paragraph{Bulk.}
No patterns are generated. The chain evolves under the LO free energy $f(\varphi)$, a single closed-form profile that produces both basins. The chain's alignment with the target is $\varphi^1$~\eqref{eq:alignment}. The non-retrieval sum is replaced by its disorder-averaged saddle value~\eqref{eq:comp_saddle}, and the softmax sum~\eqref{eq:softmax_sum} reduces to two terms,
\begin{equation}
	\ln S(\varphi^1) = \ln \bigl[\e^{\Bnet N(\varphi^1 - 1)} + \e^{N(\alpha + \gmax(\Bnet) - \Bnet)}\bigr]\,,
	\label{eq:bulk-logS}
\end{equation}
at $\mathcal{O}(1)$ cost per step, which lets Bulk reach $N = 10^5$ and beyond. The energy $H = -\Bnet^{-1}\ln S(\varphi^1)$ depends on the state only through $\varphi^1$, so the chain moves $\varphi^1$ itself. Each step proposes $\varphi' = \varphi^1 + \sigma\eta$, with $\eta \sim \mathcal N(0,1)$. It is accepted with probability $\min\{1, \e^{[H(\varphi^1)-H(\varphi')]/T}\,h(\varphi')/h(\varphi^1)\}$, where $h$ is the exact density~\eqref{eq:exact_density}.

\begin{figure*}[t]
\centering
\includegraphics[width=0.9\textwidth]{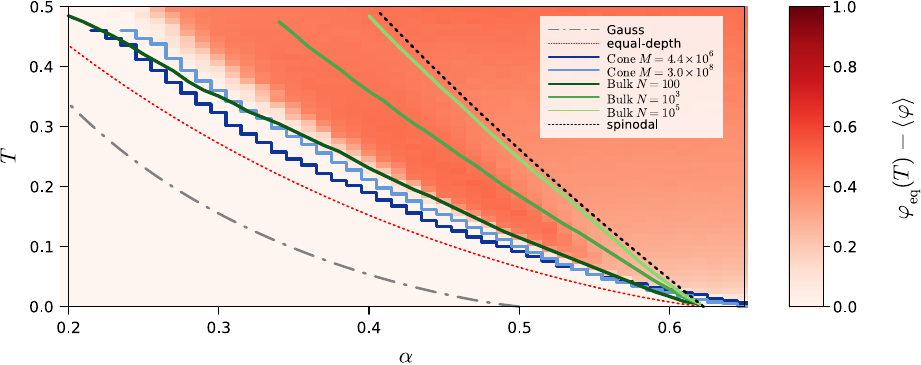}
\caption{$(\alpha, T)$ stability diagram at $\Bnet = 1$. Heatmap:
$\varphi_{\mathrm{eq}}(T) - \langle\varphi\rangle$ from the
$M = 3.0 \times 10^8$ Cone MC run. Blue staircases: Cone retrieval
boundary at threshold $0.02$ (roughly 5\% of chain endpoints escaped) for
$M = 4.4 \times 10^6$ (dark) and $M = 3.0 \times 10^8$ (light). Green
curves: Bulk retrieval boundary at $T_{\mathrm{MC}} = 10^5$ and
$N = 100, 10^3, 10^5$, dark to light with $N$. The light-green
$N = 10^5$ curve lies close to the spinodal. Reference curves: equal-depth curve $\acEd(\Bnet, T)$~\eqref{eq:capacity_T} (red dotted), spinodal $T_{\mathrm{sp}}$~\eqref{eq:spinodal} (black dotted), Gaussian baseline by Petrova et~al.~\citeyearpar{icml2026theory} (grey dash-dotted).}
\label{fig:heatmap}
\end{figure*}

The Full/Cone step becomes microscopic at such $N$, so here we instead use a curvature-matched step,
\begin{equation}
\sigma^2 \equiv \frac{2 T}{N\gamma(\varphi_{\rm eq})}\,,
\label{eq:bulk-sigma}
\end{equation}
where $\gamma(\varphi)$ is the curvature:
\begin{equation}
\gamma(\varphi) \equiv f''(\varphi)
              = \frac{T\,(1 + \varphi^2)}{(1 - \varphi^2)^2}\,.
\label{eq:bulk-gamma}
\end{equation}
The $T$ in $\sigma$ cancels against $T$ in $\gamma$, so $\sigma$ depends on $T$ only through $\varphi_{\rm eq}(T)$ and scales as $N^{-1/2}$, like the thermal spread of $\varphi^1$ in the basin. The density $h$ vanishes at the target $\varphi^1 = 1$, so we initialise at the basin minimum $\varphi^1 = \varphi_{\rm eq}(T)$~\eqref{eq:phi_eq}, where the acceptance is $\approx 0.6$ at every $N$. There is no disorder: the LO landscape is determined by $(\alpha, T)$ alone. At each $(\alpha, T)$ we run 64 independent chains for $T_{\mathrm{MC}}$ steps and record the final target alignment, averaged across chains. Averaging the alignment over the last 20\% of each run, as Full and Cone do, moves the boundary by at most $0.01$ in $T$ at every load.

The three schemes validate different things. Full uses all $M$ patterns and is the ground-truth reference; its only approximation is Monte Carlo noise. Cone replaces the patterns with $\varphi^\mu(\bxi^1) < \varphi_{\rm keep}$ (almost all of $M$, and almost orthogonal to the target) by the analytical bulk integral~\eqref{eq:cbulk}. Bulk drops the explicit patterns and uses the LO saddle value in $\ln S$~\eqref{eq:bulk-logS}; the convergence of its boundary to the spinodal as $N$ grows validates the LO Kramers picture in the asymptotic limit.

\section{Stability diagram}
\label{sec:results}

We mapped the stability diagram
on an $(\alpha, T)$ grid: $\alpha \in [0.20, 0.65]$ in steps of $0.01$ ($46$ nodes, extended to $0.70$ in the $M = 4.4 \times 10^6$ Cone run), $T \in [0.005, 0.495]$ in steps of $0.01$ ($50$ nodes). A single NVIDIA RTX A6000 (48 GB) GPU fits $M \approx 4.4 \times 10^6$ patterns for Full (\texttt{Float32}), giving $N$ from $76$ at $\alpha = 0.20$ to $24$ at $\alpha = 0.65$; the sweep takes $26$ days.

The Cone scheme runs at much larger budgets. With $\varphi_{\rm keep} = 0.40$, $K$ stays below $1.3\%$ of $M$ in every cell, so at $M = 3.0 \times 10^8$ Cone reaches $N$ from $98$ at $\alpha = 0.20$ to $30$ at $\alpha = 0.65$. The gain in $N$ over Full is modest, but the wall-clock saving is enormous: at the shared budget $M = 4.4 \times 10^6$ the sweep takes $7$ hours; the full $M = 3.0 \times 10^8$ sweep takes $7$ days.

The Bulk scheme needs no GPU. Despite a much larger $N$ reach than Full or Cone, the cost is orders of magnitude lower, which lets us run several $N$ on the same diagram and read the $N$-dependence of the boundary directly.

The Full runs test two predictions of Section~\ref{sec:theory} directly. First, no competing pattern lies inside the retrieval cap. At $T = 0.005$ the chain stays at the target, so its largest alignment with any other pattern is the $\varphi_{\max}$ of that disorder. The median of this alignment over the 32 disorders agrees within $0.01$ with the exact extreme-value prediction at the same $N$ and $M$, and it lies below $\varphi_c$ at all 46 loads. Second, the non-retrieval sum $S_{\rm nr}$ is collective above $\alpha^*$ and dominated by a few terms below it. At $\alpha = 0.5$ the ${\approx}\,1800$ patterns in the window $|\varphi - \varphi^*| < 0.05$ carry $40\%$ $[37, 42]$ of $S_{\rm nr}$ at the target, whereas the leading term holds only $3.3\%$ $[2.3, 7.0]$ and the top ten together $15\%$ $[11, 18]$. Each value is a median over the disorders, with the 16th--84th percentiles in brackets. At $\alpha = 0.22 < \alpha^*$ no pattern typically lies in this window, and the top ten hold $80\%$ $[68, 92]$. 

Fig.~\ref{fig:heatmap} shows the $(\alpha, T)$ stability diagram at $\Bnet = 1$, from the Cone scheme at two budgets, $M = 4.4 \times 10^6$ and $M = 3.0 \times 10^8$. The heatmap encodes the residual $\varphi_{\mathrm{eq}}(T) - \langle\varphi\rangle$ from the $M = 3.0 \times 10^8$ run: white where the chain remains in the retrieval basin, red where it escapes to the non-retrieval basin. The Gaussian prediction of~Petrova et~al. sits deep in the retrieval domain at every $T$. That curve is where the retrieval and non-retrieval free energies are equal. Under our spinodal criterion~\eqref{eq:capacity_T_sp} at $T = 0.1$, the Gaussian density gives $\alpha_c = 0.451$, against $0.574$ for the exact one.

The blue staircases trace the threshold
\begin{equation}
    \varphi_{\mathrm{eq}}(T) - \langle\varphi\rangle = 0.02
    \label{eq:threshold}
\end{equation}
along the boundary. At each $\alpha$ the boundary is the lowest $T$ at which the residual, after a three-cell running median in $T$, exceeds $0.02$. The boundary is then smoothed by a five-point running mean in $\alpha$ and made non-increasing. The residual equals the escaped fraction times the alignment drop, which is close to $0.4$, so $0.02$ corresponds to about $5\%$ of chains escaped. By the same rule at $M = 4.4 \times 10^6$, the Full boundary lies below Cone at all 44 loads $\alpha = 0.22$--$0.65$, within $0.01$ in $T$ except at four of them with $\alpha \le 0.26$, where the gap reaches $0.02$. Resampling the 32 disorders gives this difference a statistical error of $0.001$--$0.009$.
At fixed $\alpha$, increasing the budget from $M = 4.4 \times 10^6$ to $M = 3.0 \times 10^8$ shifts the boundary to higher $T$. The expected destination at $N \to \infty$ is the spinodal $T_{\rm sp}(\alpha, \Bnet)$~\eqref{eq:spinodal}: below it the chain escapes only on the Kramers time $\tau_K \sim \e^{N \Delta f / T}$ (Sec.~\ref{sec:theory}), which grows exponentially with $N$. At the $N$ values reached by the Cone sampler ($N \leq 98$) the boundary is still far from the spinodal. Its proximity to the equal-depth line $\acEd(\Bnet, T)$~\eqref{eq:capacity_T} is incidental: $\acEd$ is not a boundary at all, and the retrieval fraction is smooth as we cross it (Sec.~\ref{sec:theory}). 

\begin{figure*}[t]
\centering
\includegraphics[width=0.9\textwidth]{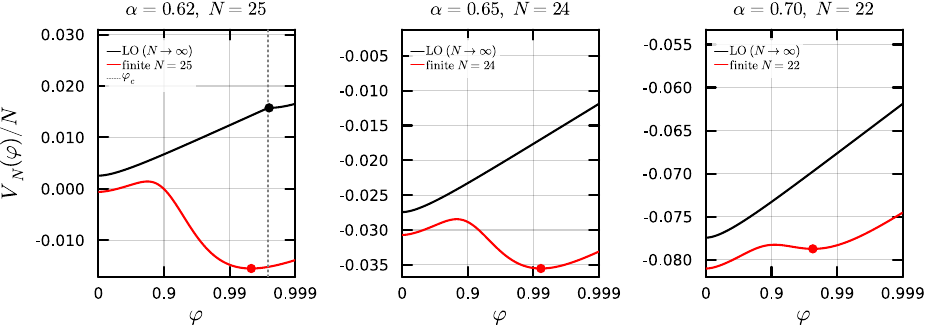}
\caption{Finite-$N$ effective potential $V_N(\varphi)/N$ at $\Bnet = 1$, $T = 0.005$, plotted against $\lg(1-\varphi)$ for three loads near and above $\ac = 0.623$. Black: leading-order landscape \eqref{eq:free_en}. Red: the finite-$N$ form~\eqref{eq:V-finite-N} at the $N(\alpha)$ corresponding to $M = 4.4 \times 10^6$. Red dots: residual-basin minima of $V_N$. Black dot (left panel): LO retrieval-basin minimum at $\varphi = \varphi_{\rm eq}(T)$. Grey dotted: LO cusp position $\varphi_c$.}
\label{fig:Veff_finite_N}
\end{figure*}

The green curves trace the Bulk boundary at the same threshold \eqref{eq:threshold},
$T_{\mathrm{MC}} = 10^5$ steps per chain, and $N = 100, 10^3, 10^5$. Here $T$ is scanned down from the spinodal, and the boundary is the first of three consecutive cells with residual below $0.02$, smoothed in $\alpha$ as above. The chain follows the two-term log-sum~\eqref{eq:bulk-logS} directly, so the line is the pure Kramers-escape boundary from the basin minimum at finite $N$. The gap to the spinodal shrinks as $N$ grows. At $\alpha = 0.50$ it drops from $\Delta T \approx 0.15$ at $N = 100$ to $0.08$ at $N = 10^3$. By $N = 10^5$ the boundary sits within $0.03$ in $T$ of the spinodal across $\alpha \in [0.40,\, 0.62]$. 

The position of each Bulk curve in $(\alpha, T)$ is determined by the Kramers escape condition $k\,T_{\rm MC} \sim 1$, with the Kramers rate $k \sim \e^{-N \Delta f(\alpha, T) / T}$~\citep{kramers1940, hanggi1990}. The barrier $\Delta f$ vanishes at the spinodal. Taking the log, the curve satisfies
\begin{equation}
	{N\Delta f(\alpha, T)}/{T} \sim \ln T_{\rm MC}.
	\label{eq:bulk_kramers}
\end{equation}
$N$ multiplies the left-hand side directly; $T_{\rm MC}$ appears only inside a log on the right. Doubling $N$ halves $\Delta f / T$ on the curve, pulling it towards where $\Delta f = 0$ (the spinodal). Multiplying $T_{\rm MC}$ by ten only adds $\ln 10 \approx 2.3$ on the right, hardly moving the curve. Concretely, going from $T_{\rm MC} = 10^5$ to $10^6$ shifts the $N = 100$ Bulk curve by no more than one spacing of the $T$-grid at low $T$, and by at most a few hundredths of $T$ above $T \approx 0.2$. The convergence to the spinodal in the figure is therefore controlled by $N$.

At low $T$ near the tip $\ac(\Bnet, 0) = 0.623$, the Cone boundary in Fig.~\ref{fig:heatmap} extends past the LO spinodal, reaching $\alpha \approx 0.70$ at $T = 0.005$. This is a finite-$N$ effect. Replacing the non-retrieval term in the softmax sum~\eqref{eq:softmax_sum} by the prefactor-corrected non-retrieval sum~\eqref{eq:comp_laplace} gives the finite-$N$ effective potential
\begin{multline}
\frac{V_N(\varphi)}{N} = 1 - \frac{1}{\Bnet N}\,
   \ln\!\left[\e^{\Bnet N \varphi} +
            \frac{\e^{\Bnet N \varphi_c(\alpha, \Bnet)}}{(1-\varphi^{*4}(\Bnet))^{1/2}} \right] \\
    - \frac{T(N-3)}{2N}\,\ln(1 - \varphi^{2})\,.
\label{eq:V-finite-N}
\end{multline}
The log-sum smooths the LO corner at $\varphi_c$ over a width $(\Bnet N)^{-1}$. When $\varphi_c$ sits just above $1$, this smoothing reaches into the physical region $\varphi < 1$ and produces a local minimum of $V_N$ slightly below $\varphi = 1$ that the LO landscape lacks.

Fig.~\ref{fig:Veff_finite_N} shows $V_N$ at $\alpha = 0.62, 0.65, 0.70$ and $T = 0.005$, for the $N(\alpha)$ that the $M = 4.4 \times 10^6$ Cone run reaches. The retrieval-basin equilibrium alignment, set by $V_N'(\varphi) = 0$, sits at $\varphi = 0.995, 0.992, 0.977$; the Cone numerical $\langle\varphi\rangle$ at the same cells is $0.995, 0.991, 0.975$, within $0.002$ at every load. $V_N$ and Cone both approximate the non-retrieval sum, and Full tests them at the two lower loads. At the same $M$ it gives $0.995$ and $0.991$, within $0.002$ of $V_N$, with a statistical error below $0.001$. As $N$ grows, the residual minimum moves away from $\varphi = 1$ and vanishes. At $\alpha = 0.65$ and $T = 0.005$ it is gone from $N = 43$ on. The deviation past the LO tip therefore closes. None of the Bulk curves in Fig.~\ref{fig:heatmap} passes the tip.

\section{Discussion}
\label{sec:discussion}

The LSE update is a softmax-attention step in which the state acts as the query and the stored patterns serve as both keys and values~\citep{ramsauer2021hopfield}. The target remains retrievable among up to $\e^{\ac N}$ stored patterns, and the capacity $\ac$ decreases as $T$ grows.

We have studied the retrieval capacity of the LSE DAM at finite temperature, both analytically and by Monte Carlo. Previous estimates rested on the Gaussian alignment density, giving the $\Bnet$-independent $\ac = 1/2$ at $T = 0$ in the condensed phase ($\Bnet \geq 1$), in conflict with the exact threshold of \citet{lucibello2024exponential}. We worked with the exact spherical density throughout: the non-retrieval sum is set by an interior saddle, and the resulting spinodal $\ac(\Bnet, T) = \Bnet \varphi_{\rm eq}(T) - g_{\max}(\Bnet)$, valid for $\alpha \ge \alpha^*$, is the saddle-dominated capacity. At $T = 0$ it reproduces this threshold at every $\Bnet$.

The cusp lines $\varphi_c(\alpha, \Bnet)$ are tangent envelopes of the exact extreme curve $\varphi_{\max}(\alpha)$ at every $\Bnet$ (Fig.~\ref{fig:varphi}, \appx{B}), so no competing pattern lies inside the retrieval cap. At large $N$, retrieval loss above $\alpha^*$ is collective, set by the bulk saddle. Below $\alpha^*$, escape goes toward one of the best-aligned patterns. The \citeauthor{ramsauer2021hopfield} capacity is a weaker lower bound, obtained by replacing the non-retrieval sum by $M$ times its largest term. It lies below $\ac(\Bnet, 0)$ at every $\Bnet$.

To validate the spinodal at large $N$, where direct evaluation of the energy is prohibitive, we developed two approximate Monte Carlo schemes tailored to the LSE kernel. The Full scheme samples all $M$ patterns, which restricts it to small $N$. The Cone scheme absorbs the patterns outside a cone around the target into a closed-form bulk constant and reaches somewhat larger $N$. The Bulk scheme generates no patterns and runs on the LO free energy at a cost per step independent of $N$. Where their reaches overlap, Cone matches Full. As $N$ grows, the Bulk boundary approaches the spinodal. At the modest $N$ that Full and Cone reach, the boundary lies below the spinodal by an amount fixed by Kramers escape, $N \Delta f / T \approx \ln T_{\rm MC}$, so convergence is controlled by $N$ and only weakly by $T_{\rm MC}$.

At low $T$ the Cone boundary extends beyond the $T = 0$ capacity. This is a finite-$N$ artefact, not a correction to the spinodal. The smoothed corner leaves a residual minimum of $V_N$ near $\varphi = 1$, at the alignment measured by Full and Cone (Fig.~\ref{fig:Veff_finite_N}). As $N$ grows, this minimum moves away from $\varphi = 1$ and disappears.

In the future, it would be interesting to extend this analysis to other log-sum kernels. A natural candidate is the LSR (Epanechnikov) kernel of~\citet{hoover2025dense}, whose distinguishing feature is the compact kernel support: each pattern contributes to the energy only when its alignment with the state exceeds a fixed threshold. The LSE Gaussian kernel, by contrast, weights every pattern smoothly at every alignment, and the saddle-dominated picture developed here may not survive the change.

The condensed and uncondensed regimes of~\citeauthor{lucibello2024exponential} are defined for kernels under which every pattern contributes to the non-retrieval sum. Compact support changes this picture. At any given chain position most patterns lie outside the kernel and contribute nothing, so only a small and ever-changing subset is active. The collective uncondensed regime we identified here, in which many patterns near an interior alignment saddle jointly set the retrieval boundary, has no obvious LSR counterpart. We expect LSR retrieval to be lost in a condensed-style mechanism, driven by a small number of well-aligned patterns rather than by a bulk saddle.

The Cone and Bulk schemes are LSE-specific. They rely on the smooth way every pattern contributes to the LSE energy. A Monte Carlo scheme suited to LSR would have to keep track only of the small set of patterns currently affecting the energy and update that set as the chain moves. We leave this design for future work.

\bibliography{aaai2026}

\ifappendices
\appendix

\section{Derivation of the prefactor in the non-retrieval sum}

\label{app:prefactor}

The Debye uniform asymptotic of the modified Bessel function~\citep[10.41.3]{olver2010nist}
gives the prefactor of~\eqref{eq:comp_saddle}. Keeping the leading ($k = 0$) term of
the asymptotic series,
\begin{equation}
I_\nu(\nu z') \sim \frac{\e^{\nu\eta(z')}}{(2\pi\nu)^{1/2}(1+{z'}^2)^{1/4}},
\end{equation}
where $z' = 2\Bnet N/(N-2)$ and
\begin{equation}
    \eta(z') = \sqrt{1+{z'}^2} + \ln\frac{z'}{1+\sqrt{1+{z'}^2}}\,.
    \label{eq:bessel_debye}
\end{equation}  
$\eta(z')$ is expanded to $\mathcal{O}(N^{-1})$ because it is multiplied by
$\nu = N/2 - 1$ in the exponent:
\begin{equation}
    \eta(z') = \eta(2\Bnet) + \eta'(2\Bnet) \frac{4\Bnet}{N} + O(N^{-2})\,,
\end{equation}
where
\begin{align}
    \eta(2\Bnet) &= 1 + 2\Bnet\varphi^* + \ln\varphi^*\,, \\
    \eta'(2\Bnet) &= \varphi^* + \frac{1}{2\Bnet}\,.
\end{align}
Then 
\begin{equation}
    \nu \eta(z') = \tfrac{N}{2} \eta(2\Bnet) - \ln\varphi^* + \mathcal{O}(1/N)\,.
\end{equation}
The $\mathcal{O}(1)$ piece $-\ln\varphi^*$ in the exponent contributes a factor
$1/\varphi^*$ to the prefactor. Using Stirling's formula
\begin{equation}
    \Gamma(N/2) \sim \sqrt{4\pi/N}\,(N/2)^{N/2}\,\e^{-N/2}
\end{equation} 
and collecting all terms in~\eqref{eq:comp_exact} to $\mathcal{O}(1)$ in the
exponent and to leading order in the prefactor reproduces the exponent
of~\eqref{eq:comp_saddle} and gives the prefactor:
\begin{equation}
S_{\rm nr} \approx \frac{\e^{N[\alpha + g_{\max}(\Bnet) - \Bnet]}}{\sqrt{1-\varphi^{*4}}}\,,
\end{equation}
with $g_{\max}(\Bnet)$ given by~\eqref{eq:saddle_value}.
At $\Bnet = 1$, $\varphi^* \approx 0.618$ and the prefactor is $\approx 1.082$, reproducing~\eqref{eq:comp_laplace}.

\section{Tangency of the cusp lines to the spherical extreme}
\label{app:tangency}

To show that the cusp lines \eqref{eq:cusp} are tangent to the
spherical-extreme curve \eqref{eq:varphi_max} at every
$\Bnet$, we need to show that the slope and the $\varphi$-intercept
coincide.

Differentiating \eqref{eq:varphi_max} once gives
\begin{equation}
\varphi_{\max}'(\alpha) \;=\; \frac{1-\varphi_{\max}^2}{\varphi_{\max}}\,,
\label{eq:tangent_slope_C}
\end{equation}
and a second differentiation gives $\varphi_{\max}''(\alpha) < 0$ for $\alpha > 0$,
so $\varphi_{\max}$ is strictly concave on $(0, \infty)$. For a concave function
every tangent line lies above the function, with equality only at the tangency
point. This is used in the lower-envelope identity below.

The cusp line at sharpness $\Bnet$,
\begin{equation}
\varphi \;=\; \alpha/\Bnet + g_{\max}(\Bnet)/\Bnet\,,
\end{equation}
has slope $1/\Bnet$ and $\varphi$-intercept $g_{\max}(\Bnet)/\Bnet$. To find the point on
the extreme curve where the tangent has the same slope, set the right-hand side
of~\eqref{eq:tangent_slope_C} equal to $1/\Bnet$:
\begin{equation}
\frac{1-\varphi^2}{\varphi} \;=\; \frac{1}{\Bnet}
\quad\Longleftrightarrow\quad
\Bnet\,\varphi^2 + \varphi - \Bnet = 0\,.
\label{eq:saddle_eq_C}
\end{equation}
This is the saddle equation and its unique positive root is the spherical saddle \eqref{eq:saddle}.
The corresponding $\alpha$ on the extreme curve follows from
$\varphi^* = \varphi_{\max}(\alpha^*)$:
\begin{equation}
\alpha^*(\Bnet) \;=\; -\tfrac12 \ln(1-\varphi^{*\,2})\,.
\label{eq:alpha_star_C}
\end{equation}

A line of slope $1/\Bnet$ passing through $(\alpha^*(\Bnet), \varphi^*(\Bnet))$ has
$\varphi$-intercept
\begin{equation}
b_{\rm tg}(\Bnet) \;=\; \varphi^* - \alpha^*/\Bnet\,.
\end{equation}
The cusp line has $\varphi$-intercept $g_{\max}(\Bnet)/\Bnet$.
Using~\eqref{eq:saddle_value}, the $\varphi$-intercepts coincide;
the two lines are therefore identical.

By the concavity statement above, the cusp line at any sharpness $\Bnet$ lies above the extreme curve, with equality only at
$\alpha = \alpha^*(\Bnet)$:
\begin{equation}
\varphi_c(\alpha, \Bnet) \;\ge\; \varphi_{\max}(\alpha) \quad \text{for all $\alpha$ and all $\Bnet > 0$}\,,
\end{equation}
with equality at one $\alpha$ for each $\Bnet$. Taking the infimum over $\Bnet$,
\begin{equation}
\varphi_{\max}(\alpha) \;=\; \inf_{\Bnet > 0} \varphi_c(\alpha, \Bnet)\,,
\label{eq:lower_envelope_C}
\end{equation}
the lower-envelope identity.

The saddle function $\varphi^*(\Bnet)$~\eqref{eq:saddle} is
continuous and strictly increasing on $(0, \infty)$ from $0$ to $1$. As $\Bnet$ sweeps $(0, \infty)$,
the tangency point $(\alpha^*(\Bnet), \varphi^*(\Bnet))$ therefore traces the
entire extreme curve $\varphi_{\max}(\alpha)$, from $(0, 0)$ at $\Bnet \to 0$ to $\varphi_{\max} \to 1$ at $\Bnet \to \infty$.

Two results follow from the geometric setup above. At $T = 0$ the
cusp line of slope $1/\Bnet$ reaches $\varphi = 1$ at
$\alpha = \Bnet - g_{\max}(\Bnet)$, which is the zero-temperature
capacity~\eqref{eq:capacity_T0} (equivalently, the spinodal at
$T = 0$).

The condition of \citet{ramsauer2021hopfield},
$\varphi_{\max}(\alpha) = 1 - \alpha/\Bnet$, is the intersection of
$\varphi_{\max}$ with the line of slope $-1/\Bnet$ through $(0, 1)$.
By~\eqref{eq:lower_envelope_C}, $\varphi_{\max}$ lies below every
cusp line, so this line crosses $\varphi_{\max}$ at strictly
smaller $\alpha$ than the cusp line at slope $1/\Bnet$ reaches
$\varphi = 1$. Their capacity $\alpha_c^R$ therefore satisfies
$\alpha_c^R < \alpha_c(\Bnet, 0)$ for every $\Bnet > 0$.

Using \eqref{eq:saddle} in
\eqref{eq:saddle_value} and then in \eqref{eq:capacity_T0}, one obtains:
\begin{equation}
\begin{aligned}
\ac(\Bnet, 0) = \Bnet - g_{\max}(\Bnet) &\;\to\; \Bnet
   && (\Bnet \to 0)\,,\\
\ac(\Bnet, 0) = \Bnet - g_{\max}(\Bnet) &\;\to\; \tfrac{1}{2}\ln\Bnet + \tfrac{1}{2}
   && (\Bnet \to \infty)\,,
\end{aligned}
\label{eq:asymptotic_C}
\end{equation}
the small- and large-$\Bnet$ limits of the zero-temperature capacity
cited in the main text.

\paragraph{Legendre transform.}
The lower-envelope identity~\eqref{eq:lower_envelope_C} and the formula
below are the two sides of a Legendre transform between
$\varphi_{\max}(\alpha)$ and $g_{\max}(\Bnet)/\Bnet$. The forward
transform takes $\varphi_{\max}$ to its conjugate,
\begin{equation}
g_{\max}(\Bnet)/\Bnet \;=\; \sup_\alpha\,\bigl[\,\varphi_{\max}(\alpha) - \alpha/\Bnet\,\bigr]\,,
\label{eq:legendre_C}
\end{equation}
with the supremum attained at $\alpha = \alpha^*(\Bnet)$ from the
slope-match condition~\eqref{eq:saddle_eq_C}. The Legendre transform
is involutive: applying it to $g_{\max}(\Bnet)/\Bnet$ recovers
$\varphi_{\max}(\alpha)$, which is exactly~\eqref{eq:lower_envelope_C}
after using the cusp-line definition~\eqref{eq:cusp}.

Differentiating~\eqref{eq:saddle_value} in $\Bnet$ and using the
envelope theorem $\p g/\p\varphi|_{\varphi^*} = 0$ gives
\begin{equation}
g_{\max}'(\Bnet) \;=\; \varphi^*(\Bnet)\,,
\label{eq:envelope_C}
\end{equation}
so $g_{\max}(\Bnet)$ is recovered by integrating $\varphi^*(\Bnet)$.
Plugging the small- and large-$\Bnet$ limits $\varphi^* \sim \Bnet$
and $\varphi^* \sim 1 - 1/(2\Bnet)$ into~\eqref{eq:envelope_C} and
integrating reproduces~\eqref{eq:asymptotic_C}.

\section{Translation of the storage-capacity bound of \citeauthor{ramsauer2021hopfield}}
\label{sec:appendix_ramsauer}

We translate the notation of \citeauthor{ramsauer2021hopfield} into ours, state what their Theorem~5 implies for retrieval, and derive Eqs.~\eqref{eq:ramsauer_bound} and~\eqref{eq:ramsauer_capacity} step by step.

\paragraph{Notation map.}
\citeauthor{ramsauer2021hopfield} use $N$ patterns
$\bm x_i \in \mathbb R^d$ on a sphere of radius
$\mathbf M:= K\sqrt{d-1}$ with sharpness $\beta$, and a query
$\bm \xi \in \mathbb R^d$. Our patterns are
$\bxi^\mu \in \mathbb R^N$, $\mu = 1, \dots, M$, on a sphere of
radius $\sqrt N$ with sharpness $\Bnet$; the target is $\bxi^1$ and
the query is taken at the target. Setting $K = 1$ in
\citeauthor{ramsauer2021hopfield}'s convention identifies the
pattern norm $\mathbf M = \sqrt{d-1}$ with our $\sqrt N$ in the
large-$N$ limit. The variable map is
\begin{center}
\begin{tabular}{lll}
\hline
\citeauthor{ramsauer2021hopfield} & here & meaning \\
\hline
$N$ & $M = \e^{\alpha N}$ & number of patterns \\
$d$ & $N$ & pattern dimension \\
$\mathbf M$ & $\sqrt N$ & pattern norm \\
$\beta$ & $\Bnet$ & softmax sharpness \\
$\bm x_i^\top \bm x_j$ & $N\,\varphi^{ij}$ & pair product \\
$\bm x_i$, $\bm \xi$ & $\bxi^i$, $\bxi^1$ & patterns, target query \\
\hline
\end{tabular}
\end{center}
With the query at the target, $\bm \xi^\top \bm x_1 = N$ and
$\bm \xi^\top \bm x_j = N\,\varphi^{1j}$ for $j \geq 2$. The
\emph{maximum competing alignment} is
$\varphi_{\max} = \max_{j \neq 1}\varphi^{1j}$.

\paragraph{Theorem~5 reading: retrieval ties to $N(1-\varphi_{\max})$.}
The separation, their Eq.~(5), is
\begin{equation*}
\Delta_i \;:=\; \bm x_i^\top \bm x_i - \max_{j \neq i}\bm x_i^\top \bm x_j.
\end{equation*}
At the target $i = 1$ we substitute the map: $\bm x_1^\top \bm x_1 = N$
and $\max_{j \neq 1}\bm x_1^\top \bm x_j = N\,\varphi_{\max}$. Hence
\begin{equation*}
\Delta_1 \;=\; N\,(1 - \varphi_{\max}).
\end{equation*}
Their Theorem~5, Eq.~(9), bounds the retrieval error of pattern
$\bm x_1$ by
\begin{equation*}
\|\bm x_1 - \bm x_1^*\| \;\leq\; 2 e\,(N-1)\,\mathbf M\,\e^{-\beta \Delta_1}.
\end{equation*}
Substituting the map ($N \to M$, $\mathbf M \to \sqrt N$,
$\beta \to \Bnet$, $\Delta_1 \to N(1-\varphi_{\max})$):
\begin{equation*}
\|\bxi^1 - \bxi^{1*}\| \;\leq\; 2 e\,M\,\sqrt N\,\e^{-\Bnet N(1-\varphi_{\max})}.
\end{equation*}
For this bound to guarantee retrieval (error below any fixed
$\epsilon$ at large $N$) we need the exponential to overcome the
prefactor, i.e.
\begin{equation*}
\Bnet N (1-\varphi_{\max}) \;>\; \ln M + O(\ln N) \;=\; \alpha N + O(\ln N),
\end{equation*}
since $M = \e^{\alpha N}$. To leading order in $N$ this is
$\varphi_{\max} < 1 - \alpha/\Bnet$. As $\varphi_{\max} \to 1$ the
exponential factor approaches $1$, the bound no longer guarantees
small retrieval error, and Theorem~5 stops securing retrieval. In
this sense Theorem~5 ties retrieval to the separation
$N(1-\varphi_{\max})$, and retrieval fails when
$\varphi_{\max} \to 1$.

\paragraph{Derivation of Eq.~\eqref{eq:ramsauer_bound}.}
The non-retrieval sum~\eqref{eq:comp_sum} is
\begin{equation*}
S_{\rm nr} \;=\; \sum_{\mu = 2}^M \e^{\Bnet N (\varphi^\mu - 1)}.
\end{equation*}
For every $\mu \geq 2$, $\varphi^\mu \leq \varphi_{\max}$ by
definition of $\varphi_{\max}$, so
\begin{equation*}
\e^{\Bnet N (\varphi^\mu - 1)} \;\leq\; \e^{\Bnet N (\varphi_{\max} - 1)}
   \;=\; \e^{-\Bnet N (1-\varphi_{\max})}.
\end{equation*}
The sum of $M - 1$ terms, each at most this maximum, satisfies
\begin{equation*}
S_{\rm nr} \;\leq\; (M-1)\,\e^{-\Bnet N (1-\varphi_{\max})}
   \;\leq\; M\,\e^{-\Bnet N (1-\varphi_{\max})}.
\end{equation*}
Using $M = \e^{\alpha N}$ on the right,
\begin{equation*}
M\,\e^{-\Bnet N (1-\varphi_{\max})}
   \;=\; \e^{N(\alpha - \Bnet(1-\varphi_{\max}))},
\end{equation*}
which is Eq.~\eqref{eq:ramsauer_bound}. The $M$-times-largest step
is the same one \citeauthor{ramsauer2021hopfield} use in their
Lemma~A4 Eq.~(134) for the softmax probability mass on non-retrieval patterns;
applying it to the unnormalised shifted sum gives the bound on
$S_{\rm nr}$ above.

\paragraph{Derivation of Eq.~\eqref{eq:ramsauer_capacity}.}
The shifted softmax sum~\eqref{eq:softmax_sum} reads
$S(\bm x) = 1 + S_{\rm nr}$ at the target, since the retrieval
term equals $\e^{\Bnet N(\varphi^1 - 1)} = 1$ for $\varphi^1 = 1$.
Retrieval requires the retrieval term to dominate, $S_{\rm nr} < 1$;
substituting the bound just derived,
\begin{equation*}
S_{\rm nr} < 1 \ \ \Leftarrow\ \ 
\e^{N(\alpha - \Bnet(1-\varphi_{\max}))} < 1
\ \ \Leftrightarrow\ \ 
\alpha < \Bnet\,(1-\varphi_{\max}),
\end{equation*}
or $\varphi_{\max} < 1 - \alpha/\Bnet$, the same threshold as in the
Theorem~5 reading. The capacity is where this inequality saturates,
$\varphi_{\max}(\alpha) = 1 - \alpha/\Bnet$. Substituting the
exact-density extreme alignment~\eqref{eq:varphi_max},
$\varphi_{\max}(\alpha) = \sqrt{1 - \e^{-2\alpha}}$,
\begin{equation*}
\sqrt{1 - \e^{-2\alpha}} \;=\; 1 - \frac{\alpha}{\Bnet},
\end{equation*}
which is Eq.~\eqref{eq:ramsauer_capacity}. The Gaussian alternative
$\varphi_{\max}(\alpha) = \sqrt{2\alpha}$, used in
Petrova et~al.~\citeyearpar{icml2026theory}, instead gives
$\sqrt{2\alpha} = 1 - \alpha/\Bnet$; at $\Bnet \to \infty$ this
reduces to $\ac = 1/2$.
\fi

\end{document}